\documentclass[review]{fcs}
\usepackage{layout}
\usepackage{subfig}
\usepackage{hyperref}
\usepackage{bm}

\title{Theory of Evolutionary Computation: What, Why, and Where To}

\author[1,2,+]{Chao Qian}
\address[1]{State Key Laboratory of Novel Software Technology, Nanjing University, Nanjing 210023, China}
\address[2]{School of Artificial Intelligence, Nanjing University, Nanjing 210023, China}

\corremail{qianc@nju.edu.cn}
\fcssetup{
  received = {month dd, yyyy},
  accepted = {month dd, yyyy},
  article-id = {1},
  first-page = {1},
}

\begin{abstract}
Evolutionary computation is a classical subfield of artificial intelligence that studies evolutionary algorithms (EAs), a class of randomized heuristic optimization algorithms. Inspired by the principles of natural evolution, particularly reproduction and natural selection, EAs iteratively improve a population of candidate solutions and are well suited to solving complex optimization problems, especially black-box and multi-objective optimization problems. They have been successfully applied to a wide range of real-world tasks, such as deep-time life evolution, protein engineering, chemical reaction pathway control, antenna design, and chip placement, to name only a few, achieving encouraging empirical performance. However, EAs have often been regarded as heuristic optimization methods lacking solid theoretical foundations. In fact, although the theoretical analysis of EAs is challenging because of their complex and highly randomized behavior, substantial effort has been devoted to their theoretical study since their inception, leading to a large body of theoretical results. Nevertheless, theoretical and empirical studies in evolutionary computation have largely developed in parallel, with relatively limited interaction. Consequently, many theoretical findings remain insufficiently understood outside the theory community within evolutionary computation. More seriously, researchers outside the evolutionary computation community may still view EAs as purely heuristic methods without a rigorous theoretical foundation. The goal of this paper is to help bridge this gap by introducing the theory of evolutionary computation, explaining why it is needed, and discussing promising future directions for the theory of EAs.
\end{abstract}


\begin{document}

\section{Introduction}

\begin{figure*}[t!]
    \centering
    \includegraphics[width=0.98\linewidth]{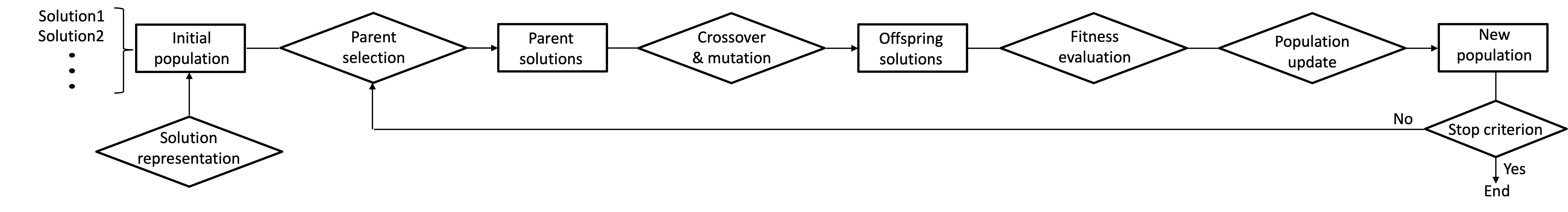}
    \caption{A general framework of EAs, including population initialization, parent selection, crossover, mutation, fitness evaluation, and population update.}
\label{fig:EA}
\end{figure*}

Evolutionary computation refers to the research area concerned with the study of evolutionary algorithms (EAs)~\cite{back:96,eiben2015introduction}, a broad class of randomized heuristic optimization algorithms inspired by natural evolution, particularly reproduction and natural selection. Given an optimization problem, an EA typically initializes a set of candidate solutions, called a \emph{population}, and iteratively improves their quality through a sequence of evolutionary operators. Specifically, \emph{parent selection} chooses parent solutions from the current population for reproduction; \emph{crossover} and \emph{mutation} are then applied to the selected parents to generate offspring solutions; \emph{fitness evaluation} assigns fitness values to the offspring, usually based on the objective function; and \emph{population update} forms the next generation, for example by replacing inferior parent solutions with high-quality offspring. A general framework of EAs is shown in Fig.~\ref{fig:EA}. EAs encompass many variants, including genetic algorithms~\cite{holland1992adaptation}, evolution strategies~\cite{Rechenberg1973es}, evolutionary programming~\cite{fogel1966artificial}, genetic programming~\cite{koza1994genetic}, differential evolution~\cite{storn1997differential}, particle swarm optimization~\cite{kennedy1995particle}, ant colony optimization~\cite{dorigo1992optimization}, and estimation of distribution algorithms~\cite{baluja1994population}. These variants differ mainly in their solution representations and variation operators.

EAs are well suited for solving complex optimization problems. During the search process, their only requirement is that the quality of candidate solutions can be evaluated. Therefore, EAs are naturally applicable to black-box optimization, where neither analytic expressions nor derivatives of the objective function are available. Owing to their population-based nature, EAs are also particularly suitable for multi-objective optimization problems, in which multiple objectives must be considered simultaneously and no single solution is universally optimal. Instead, the goal is to identify a set of solutions representing different trade-offs among the objectives, known as \emph{Pareto optimal} solutions. In a single run, EAs can directly produce a population of solutions that approximates the Pareto optimal set.

EAs have been successfully applied to many complex real-world optimization problems. Below are several representative examples. The principles of genetic variation and selection have been used to engineer proteins for challenging chemical tasks; notably, the first directed evolution of enzymes~\cite{chen1993tuning} contributed to the work recognized by the 2018 Nobel Prize in Chemistry. In~\cite{assion1998control}, EAs were employed to selectively control chemical reaction pathways, leading to improved yields of desired products. In~\cite{hornby2011computer}, EAs were used to design a compact X-band spacecraft antenna for NASA’s Space Technology 5 mission. The automatically evolved antenna achieved substantially higher efficiency—about 97\%, compared with 38\% for the conventional design—and was selected for flight. EAs have also been used to optimize biodiversity curves for studying deep-time life evolution, generating high-resolution biodiversity curves for marine invertebrates from the Cambrian to the Early Triassic~\cite{fan2020high} and for global marine foraminifera across the Eocene--Oligocene transition~\cite{lu2026complex}. More recently, EAs have been applied to chip placement~\cite{DBLP:conf/nips/Shi0L023,xue2026bboplace}, reducing wirelength by 80\% compared with AlphaChip~\cite{mirhoseini2021graph}.

Despite their many successful applications, EAs have often been regarded as heuristic optimization algorithms lacking solid theoretical foundations. In fact, though the theoretical analysis of EAs is difficult due to their complex, highly randomized behaviors, substantial effort has been devoted to the theoretical study of EAs since their inception, ranging from the classical schema theorem~\cite{holland1992adaptation} to modern running time analyses. A large body of theoretical results has been established~\cite{neumann2010bioinspired,auger2011theory,jansen2013analyzing,qian19el,doerr-20-book}. However, theoretical and empirical studies in evolutionary computation have largely developed in parallel, with relatively limited interaction. As a result, many theoretical findings are not well understood outside the theory community within evolutionary computation. More seriously, researchers outside the evolutionary computation community may still view EAs as purely heuristic methods without a rigorous theoretical foundation.

The goal of this paper is to help bridge this gap. We first introduce what the theory of evolutionary computation is. Rather than providing a comprehensive review of existing theoretical results, we describe how theoretical studies of EAs have developed and present several representative results. We then discuss why the theory of evolutionary computation is needed. Through illustrative examples, we show how it can contribute from three perspectives: understanding the behavior of EAs, guiding the design of EAs, and developing EAs with theoretical guarantees. We also emphasize that theoretical analysis and empirical investigation are complementary. Finally, we discuss promising future directions for the theory of EAs, with particular attention to the theoretical analysis of learning-guided EAs and EAs combined with large language models (LLMs). Overall, this paper is intended as a perspective review of the theory of evolutionary computation, illustrated through representative results, with running time analysis serving as the main theoretical lens.

\section{What Is the Theory of Evolutionary Computation?}

A theory is a rational form of abstract thinking about a phenomenon, or the outcome of such thinking, and it may take different forms. For example, experimentally guided theory involves designing experiments to empirically investigate a question, while descriptive theory aims to describe, measure, or quantify observations. In some contexts, theory may also refer to unproven claims or conceptual explanations. In this paper, however, by \emph{theory} we specifically mean mathematically proven results.

\paragraph{Schema Theorem} In early theoretical studies of EAs, researchers sought to explain how the population of a genetic algorithm evolves from one generation to the next, leading to the classic schema theorem~\cite{holland1992adaptation}. A schema $H$ is defined as a template with a ``don't-care'' symbol $\#$, and thus represents a subspace of the search space. For example, the schema $H=01\#1\#$ fixes the first, second and fourth bits to 0, 1, and 1, respectively, while allowing the third and fifth bits to take either binary value. Let $m(H,t)$ denote the number of solutions matching schema $H$ in the population at generation $t$, and $E[m(H,t)]$ denote its expectation. The schema theorem is typically stated for the simple genetic algorithm, which initializes a population of binary strings, repeatedly selects parents with fitness proportional selection, applies one-point crossover and bit-wise mutation to generate offspring, evaluates them, and directly replaces the old population by the offspring population. The theorem characterizes the expected change in the number $m(H,t)$ of solutions matching a schema $H$, and can be written as
\begin{equation}
\begin{aligned}\label{eq-schema-theorem}
E[m(H,t+1)]\geq m(H,t)\frac{\bar{f}(H,t)}{\bar{f}(t)}\cdot \left(1- p_{\mathrm{c}}\frac{d(H)}{n-1}\right)\cdot (1-p_{\mathrm{m}})^{o(H)},
\end{aligned}
\end{equation}
where $\bar{f}(H,t)$ is the average fitness of solutions matching $H$ in the population, $\bar{f}(t)$ is the average fitness of solutions in the whole population, $n$ is the solution length, and $p_{\mathrm{c}}$ and $p_{\mathrm{m}}$ are the probabilities of applying one-point crossover and flipping each bit by bit-wise mutation, respectively. The defining length $d(H)$ is the distance between the outermost defined positions in $H$, and the order $o(H)$ is the number of fixed positions, i.e., the number of positions not occupied by $\#$.

The three factors on the right-hand side of Eq.~\eqref{eq-schema-theorem} correspond to the effects of parent selection, crossover, and mutation, respectively. Let $N$ denote the population size. The first factor, $m(H,t)\frac{\bar{f}(H,t)}{\bar{f}(t)}$, can be rewritten as $N\frac{m(H,t)\cdot \bar{f}(H,t)}{N\cdot \bar{f}(t)}$. Here, $\frac{m(H,t)\cdot\bar{f}(H,t)}{N\cdot \bar{f}(t)}$ is the probability that fitness-proportionate selection chooses a parent belonging to schema $H$. Hence, this factor gives the expected number of selected parents matching $H$. The second factor, $1- p_{\mathrm{c}}\frac{d(H)}{n-1}$, is a lower bound on the probability that one-point crossover does not disrupt 
$H$, since disruption can occur only when crossover is applied and the crossover point falls between the outermost fixed positions of 
$H$. The third factor, $(1-p_{\mathrm{m}})^{o(H)}$, is the probability that bit-wise mutation does not disrupt $H$, namely, that none of the $o(H)$ fixed bits of $H$ is flipped. Thus, the schema theorem provides insight into how selection and variation affect the representation of schemata in the population: short, low-order schemata with above-average fitness are more likely to survive. However, the theorem also has clear limitations. First, it primarily analyzes the survival of existing schemata under selection, crossover, and mutation, while saying little about how useful schemata are discovered or created. Second, it mainly characterizes the local behavior of EAs, describing the expected change from generation $t$ to generation $t+1$, but does not explain long-term evolutionary dynamics over many generations.

\paragraph{No Free Lunch Theorem}

After the schema theorem, the no free lunch (NFL) theorem~\cite{wolpert1997no} is another classic result in the theory of EAs. In fact, it applies more broadly to general black-box optimization algorithms. The theorem characterizes the relationship between the performance of a black-box optimization algorithm and the class of optimization problems to which it is applied. Its main result can be written as
\begin{equation}
\begin{aligned}\label{eq-nfl}
\sum_f\sum_{d^y_m}\Phi(d^y_m)P(d^y_m\mid f,m,\mathcal{A}_1)=\sum_f\sum_{d^y_m}\Phi(d^y_m)P(d^y_m\mid f,m,\mathcal{A}_2).
\end{aligned}
\end{equation}
Both sides of Eq.~\eqref{eq-nfl} represent the aggregate expected performance of two algorithms $\mathcal{A}_1$ and $\mathcal{A}_2$, after $m$ samplings over all possible objective functions $f$. Here, $d^y_m$ denotes the sequence of objective-function values obtained from the $m$ sampled solutions when an algorithm is run on $f$, and $P(d^y_m\mid f,m,\mathcal{A})$ is the probability that algorithm $\mathcal{A}$ generates this sequence. The function $\Phi(d^y_m)$ is a performance measure; for example, for minimization, it may return the minimum value observed in $d^y_m$.

The NFL theorem in Eq.~\eqref{eq-nfl} shows that any two black-box optimization algorithms, including EAs, have the same average performance over all problems under a uniform distribution. In other words, no optimizer is universally superior when all possible problems are considered equally likely. A related result also holds for supervised learning algorithms\cite{wolpert1996lack}. However, the practical applicability of the NFL theorem is limited, since real-world problems typically do not follow a uniform prior over all possible functions.

\paragraph{Convergence}

As optimization algorithms, EAs have naturally attracted considerable research attention regarding their convergence, an important theoretical property. The goal of convergence analysis is to determine whether EAs can find an optimal solution with probability one as the number of generations tends to infinity. In~\cite{rudolph1998finite}, it was proved that convergence is guaranteed if the EA uses global reproduction operators, which have a positive probability of reaching any solution, and preserves the best solutions found so far. That is,
\begin{equation}
\begin{aligned}\label{eq-convergence}
\lim_{t\rightarrow +\infty} P(\xi_t \in \mathcal{X}^*)=1,
\end{aligned}
\end{equation}
where $\xi_t$ denotes the state corresponding to the population at generation $t$, $\mathcal{X}^*$ denotes the set of optimal solutions, and $\xi_t \in \mathcal{X}^*$ means that at least one optimal solution has been found.

It is straightforward to verify Eq.~\eqref{eq-convergence} under the above conditions. Assume that the state space is finite. Because the reproduction operator is global, there exists a value $\epsilon>0$ such that, from any non-optimal state \(x\), the probability of generating at least one optimal solution in the next generation is at least \(\epsilon\), i.e., $P(\xi_{t+1}\in \mathcal{X}^* \mid \xi_t=x)\ge \epsilon$.
Moreover, since the best solutions found so far are preserved, once an optimal solution appears in the population, it will not be lost. Hence, for any \(t\), $P(\xi_t\notin \mathcal{X}^*) \le (1-\epsilon)^t$. Letting \(t\to\infty\) yields $\lim_{t\to\infty}P(\xi_t\notin \mathcal{X}^*)=0$, or equivalently, $\lim_{t\to\infty}P(\xi_t\in \mathcal{X}^*)=1$. Therefore, Eq.~\eqref{eq-convergence} holds.

The two sufficient conditions for Eq.~\eqref{eq-convergence} are often satisfied in practice. First, the mutation operator commonly used in EAs can usually reach any solution with positive probability. For example, in pseudo-Boolean optimization, the standard bit-wise mutation operator flips each bit independently with probability $p_{\mathrm{m}}=1/n>0$, and therefore can generate any solution with positive probability. Second, to achieve stable performance, EAs often employ elitism mechanisms that preserve the best solutions found so far. Hence, many practical EAs satisfy these conditions and are guaranteed to converge in the sense of Eq.~\eqref{eq-convergence}.

\paragraph{Running Time Complexity}

Convergence guarantees are desirable, but they are not sufficient. In practice, users are often more interested in how long an EA takes to find an exact or approximate optimal solution for a given optimization problem. Therefore, running time complexity has become a central topic in the theoretical analysis of EAs. The running time of an EA is typically defined as the number of fitness evaluations, i.e., evaluations of the objective function $f(\cdot)$, performed until a desired solution is found for the first time. This is because fitness evaluation is often the most computationally expensive component of an EA. In exact analysis, the desired solutions are optimal solutions. In approximate analysis, the desired solutions are those satisfying an $\alpha$-approximation guarantee. For maximization problems, an $\alpha$-approximation means that the objective value $f(\bm{x})$ of a solution is at least $\alpha$ times the optimal value $\mathrm{OPT}$, i.e., $f(\bm{x}) \geq \alpha \cdot \mathrm{OPT}$, where $\alpha \in [0,1]$. For minimization problems, it means $f(\bm{x}) \leq \alpha \cdot \mathrm{OPT}$, where $\alpha \geq 1$. Since EAs are randomized algorithms, their running time is a random variable; hence, the expected running time is commonly analyzed.

\subparagraph{Running time analysis methods}\quad To analyze the running time of an EA on a given problem, several general analysis methods have been proposed. These methods provide systematic tools for studying EAs on a wide range of problems, avoiding purely ad hoc analyses from scratch. Representative methods include fitness-level methods, drift analysis, and switch analysis.

Fitness-level methods~\cite{droste2002analysis,sudholt2012new} are commonly used to analyze the running time of elitist EAs, where the best solution found so far is never lost. The main idea is to partition the solution space into levels according to fitness values and then estimate the transition probabilities of moving to higher levels (i.e., solution space with better fitness values). These probability estimates can then be used to derive bounds on the expected running time. Variants and generalizations of the fitness-level methods have also been developed for non-elitist EAs, which allow transitions to lower levels~\cite{dang2016runtime,corus2017level}; parallel EAs~\cite{lassig2014general}; multi-objective EAs (MOEAs)\cite{dang2024level}; and settings requiring tail bounds on the running time\cite{witt2014fitness}, among others.

Drift analysis~\cite{hajek1982hitting,he2001drift} introduces a distance function to measure the distance from any state (i.e., population) to the target state space. Based on this distance function, drift analysis estimates the expected one-step progress of an EA toward the target. The expected number of steps required to reach the target can then be bounded through dividing the initial distance by the expected progress per step. Multiplicative drift analysis~\cite{doerr2012multiplicative} is easier to apply when the expected progress is roughly proportional to the current distance to the target space.

Simplified negative drift analysis~\cite{oliveto2011simplified,oliveto2012erratum} was proposed to establish exponential lower bounds on the running time of EAs. It requires two conditions: a constant negative drift, meaning that the process moves away from the target per step in expectation, and exponentially decaying probabilities of large jumps toward or away from the target state. To relax the requirement of constant negative drift, variants of simplified negative drift analysis have been developed, such as simplified negative drift with self-loops~\cite{rowe2014choice} and scaling~\cite{oliveto2014runtime}.

Unlike the above approaches, switch analysis~\cite{Yu15,yu2015running} compares the expected running time of two EA processes. To analyze a given target EA on a given problem, switch analysis compares its expected running time with that of a reference EA process. The reference process can be specially designed to resemble the target process while being easier to analyze. The intuition is that, if the difference between the two processes can be bounded in terms of their one-step changes, then the difference between their expected running times can be obtained by summing these one-step differences. Through such a comparison, one can avoid directly analyzing the long-term behavior of a complicated EA process, thereby simplifying the analysis.

\subparagraph{Running time analysis results} \quad Built upon these general methods for running time analysis, a series of theoretical results on EAs have been derived to investigate their efficiency and the influence of their major components on performance, including population, parent selection, crossover, mutation, fitness evaluation, and population update. Due to the difficulty of such analyses, early theoretical studies of EAs focused mainly on the simple (1+1)-EA, which has a population size of 1 and uses mutation only, and on artificial problems. One famous result is that the expected running time of the (1+1)-EA for finding the optimum of any linear pseudo-Boolean function is $O(n\log n)$~\cite{droste2002analysis}, where $n$ denotes the problem size. Later, the focus gradually shifted to more practical EAs with populations and crossover, as well as to NP-hard combinatorial optimization problems~\cite{auger2011theory,neumann2010bioinspired,jansen2013analyzing,qian19el,doerr-20-book}. For example, the expected running time of the $(\mu+\lambda)$-EA, where $\mu$ and $\lambda$ denote the population size and the number of offspring solutions generated in each generation, respectively, for the planar Euclidean traveling salesperson problem is polynomial in the number $n$ of cities for any fixed number $k$ of inner points, with the upper bound depending exponentially or factorially on $k$~\cite{sutton2014parameterized}. Running time analysis has also performed for specific variants of EAs, such as estimation of distribution algorithms~\cite{chen2010analysis}, ant colony optimization~\cite{doerr2011runtime}, particle swarm optimization~\cite{sudholt2010runtime}, genetic programming~\cite{wagner2015performance}, and evolution strategies~\cite{akimoto2018drift}.

Recently, running time analysis of EAs in real-world optimization scenarios has attracted growing interest, including noisy, dynamic, and multi-objective optimization. In practice, optimization tasks are often conducted in noisy environments, where the fitness evaluation of solutions may be inaccurate. When coping with noise, the (1+1)-EA is efficient only under low noise levels. For example, for the OneMax problem (which aims to maximize the number of 1-bits of a Boolean vector solution) under one-bit noise, the maximum noise level that still allows the (1+1)-EA to find an optimal solution within polynomial running time is $O(\log n/n)$~\cite{droste2004analysis}, where the noise level is characterized by the probability of noise occurrence and $n$ denotes the problem size. Subsequently, several noise-handling strategies, such as increasing the population size~\cite{giessen2016robustness,qian2021analysis}, threshold selection~\cite{qian2018analyzing}, and sampling~\cite{qian2018effectiveness,bian2021robustness}, have been proven to be robust against noise. These strategies can reduce the running time of EAs from exponential to polynomial under high noise levels.

Real-world optimization tasks may also change dynamically, with objective functions and constraints—representing, for example, user preferences and available resources—varying over time. Running time analysis of EAs in dynamic optimization aims to characterize their ability to adapt to such changes by estimating the time required to maintain or recover solution quality after the optimization problem changes. Existing theoretical results have generally demonstrated the advantages of EAs in dynamic optimization. For example, simple EAs can efficiently reoptimize after changes in linear functions under dynamically changing uniform constraints~\cite{shi2019reoptimization}, dynamic makespan scheduling problems with changing jobs~\cite{neumann2015runtime}, dynamic weighted vertex cover instances with changes to vertex weights or graph structure~\cite{shi2021runtime}, dynamic graph coloring problems where edges are added to the current graph~\cite{bossek2021time}, and dynamic result diversification problems with time-varying objective functions~\cite{qian2022result}.

\begin{table*}[t!]
\centering
\caption{A brief summary of the main theories of evolutionary computation, including the questions they answer and their known limitations.}
\label{tab:theory}
\begin{tabular}{m{4.5cm}|m{6cm}|m{6cm}}
\hline
Theory of evolutionary computation  & Question it answers  & Known limitation \\
\hline
Schema theorem~\cite{holland1992adaptation} & How does the population of a genetic algorithm evolve from one generation to the next? & It primarily analyzes the survival of existing schemata, without explaining how useful schemata are discovered or created; it mainly characterizes the local behavior of EAs rather than long-term evolutionary dynamics across many generations. \\ \hline
No free lunch theorem~\cite{wolpert1997no} & Can any black-box optimization algorithm, including EAs, outperform all others across all possible optimization problems? & It assumes a uniform prior over all possible problems, which real-world problems typically do not follow.\\ \hline
Convergence~\cite{rudolph1998finite} & Can EAs find an optimal solution with probability one as the number of generations tends to infinity? & It does not reflect users’ practical concerns, since real-world computational resources are limited.\\ \hline
Running time complexity~\cite{neumann2010bioinspired,auger2011theory,jansen2013analyzing,qian19el,doerr-20-book} & How long does an EA take to find an exact or approximate optimal solution for a given optimization problem? & The current main focus of EA theory \\ \hline
\end{tabular}
\end{table*}

In real-world optimization scenarios, the objective is usually not unique. Instead, multiple objectives often need to be considered simultaneously, and the goal is to find the Pareto optimal set (or the Pareto front, i.e., the set of objective vectors of the Pareto optimal solutions), which represents different optimal trade-offs among the objectives. As discussed above, EAs are population-based, that is, they maintain a set of solutions. This population-based nature naturally matches the requirement of multi-objective optimization to obtain a set of trade-off solutions, making EAs the most popular tool for this setting. For multi-objective optimization, the running time of EAs is typically measured by the number of calls to the objective vector $\bm{f}$ until the Pareto front, or an approximation of it, is found. Early running time analyses~\cite{LaumannsTEC04,Neumann07,Giel10,doerr2013lower,bian2018tools} primarily focused on simple MOEAs, such as SEMO/GSEMO, on various synthetic and combinatorial multi-objective optimization problems, deriving bounds on their expected running time. SEMO/GSEMO uses one-bit or bit-wise mutation to generate one offspring solution in each iteration and maintains the non-dominated solutions generated so far in the population. In multi-objective optimization, a solution is said to dominate another if it is at least as good in every objective and strictly better in at least one objective. Some early theoretical studies~\cite{auger2009theory,bringmann2010efficient,bringmann2013approximation} also aimed to understand the principles underlying the hypervolume indicator, one of the most widely used indicators for assessing the approximation quality of the Pareto front. The hypervolume indicator measures the volume of the portion of the objective space dominated by the approximation set and bounded by a reference point. Recently, attention~\cite{horoba2010approximating,huang2021runtime,zheng2021first,bian23stochastic,wietheger23nsgaiii,Ren2024spea2} has shifted toward practical and widely used MOEAs, such as MOEA/D~\cite{zhang2007moea}, NSGA-II~\cite{deb-tec02-nsgaii}, SMS-EMOA~\cite{beume2007sms}, NSGA-III~\cite{deb2014nsgaiii}, and SPEA2~\cite{zitzler2001spea2}. Moreover, the effectiveness of various MOEA components has also been investigated, including diverse parent selection strategies~\cite{LaumannsTEC04,plateaus10,osuna2020diversity,friedrich2011illustration,bian2022better}, crossover~\cite{Qian13,doerr2023crossover,dang2023crossover}, heavy-tailed mutation~\cite{doerr2023ojzj,Sun2026integer}, stochastic population update~\cite{bian23stochastic,zheng2024sms}, aging-based population update~\cite{li2025scalable}, selection hyper-heuristics~\cite{qian-ppsn16-hyper}, the use of archives~\cite{bian2024archive,ren2026not}, information beyond dominance~\cite{dang2025dominance}, interactive mechanisms~\cite{lu2024imoea}, and mechanisms for encouraging population diversity in the solution space~\cite{ren2024multimodel,lv2027diversity}.

Most of the running time analysis results discussed above concern EAs for discrete optimization, whereas the running time analysis of evolution strategies has mainly focused on continuous optimization~\cite{jagerskupper2007algorithmic,akimoto2018drift,jiang2018improved}. For more comprehensive overviews of running time analysis of EAs, please refer to~\cite{neumann2010bioinspired,auger2011theory,jansen2013analyzing,qian19el,doerr-20-book}. Table~\ref{tab:theory} briefly summarizes the main theories of evolutionary computation introduced above, highlighting the questions they answer and their known limitations.

\section{Why Do We Need a Theory of Evolutionary Computation?}

In this section, we will explain why a theory of evolutionary computation is needed and how useful it can be. We will illustrate its role from three perspectives: understanding the behavior of EAs, guiding the design of EAs, and developing EAs with theoretical guarantees. Since it is impossible to cover all related results, we will use several representative examples to illustrate each perspective. To make the discussion easier to follow, these examples will be organized according to the general procedure of EAs and will cover their main components, including the population, parent selection, crossover, mutation, fitness evaluation, and population update.

Tables~\ref{tab:understanding} and~\ref{tab:guiding} summarize the representative examples used to illustrate how theory helps us understand the behavior of EAs and guide their design, respectively. To demonstrate how theory can contribute to the development of EAs with theoretical guarantees, we discuss EAs designed for the general subset selection problem. These algorithms have provable approximation guarantees, that is, bounded approximation performance in the worst case. In particular, they achieve the best-known polynomial-time approximation guarantees for subset selection and several of its variants, and can obtain better approximation guarantees than state-of-the-art methods, such as greedy algorithms and local search, in noisy and dynamic environments.



\begin{table*}[t!]
\centering
\caption{Representative examples to show how theory helps us understand the behavior of EAs.}
\label{tab:understanding}
\begin{tabular}{m{6.3cm}|m{7.1cm}|c}
\hline
EA component & Insight: why it works  & Representative references \\
\hline
Population diversity & Strengthens EAs’ global exploration by preserving alternative search paths, maintaining promising genetic material, enabling exploration of multiple attraction basins, and reducing premature convergence & \cite{friedrich2009analysis,oliveto2019benefits,osuna2019runtime,qian2024quality} \\ \hline
Bi-objective formulation for constraint handling & Retains infeasible yet high-objective-value solutions by making them incomparable with more feasible but lower-quality ones, thereby preserving diversity and enabling shortcuts through infeasible regions toward high-quality feasible solutions & \cite{neumann-nc06-mst-easier,friedrich-ecj10-cover,neumann-algo11-cut,qian-ijcai15}\\ \hline
Diversity-based parent selection for MOEAs & Favors parent solutions in sparse or underexplored regions to balance search effort, maintain solution spread, and accelerate construction of the complete Pareto front & \cite{osuna2020diversity} \\ \hline
Crossover & Recombines useful genetic materials discovered by different solutions in the population, accelerating the search for the global optimum or Pareto front & \cite{jansen2002analysis,doerr2012crossover,Qian13,doerr2023crossover,dang2023crossover} \\ \hline
Archive for MOEAs & Stores all generated non-dominated solutions to prevent the loss of Pareto-optimal solutions, allowing MOEAs to focus on discovering new ones with a small population, thereby accelerating the search & \cite{bian2024archive,ren2026not} \\
\hline
\end{tabular}
\end{table*}

\begin{table*}[t!]
\centering
\caption{Representative examples to show how theory can guide the design of EAs.}
\label{tab:guiding}
\begin{tabular}{m{3cm}|m{2.9cm}|m{7.1cm}|c}
\hline
Standard EA component & Theory-inspired improved alternative & Insight: why it works  & Representative references \\
\hline
Standard bit-wise mutation & Heavy-tailed mutation & Reduces the probability of flipping a small number of bits slightly and increases that of larger flips, strengthening the ability to escape local optima & \cite{doerr2017fast} \\ \hline
Fitness reevaluation in noisy optimization & Fitness reevaluation with threshold selection & Accepts offspring only when fitness improves over the parent by a threshold, filtering noise-induced false progress and improving robustness against noise & \cite{qian2018analyzing}\\ \hline
Deterministic population update in MOEAs & Stochastic population update & Retains inferior solutions with some probability, enabling the search to traverse suboptimal regions near Pareto-optimal areas via small jumps instead of the larger jumps required by deterministic update & \cite{bian23stochastic} \\ \hline
\end{tabular}
\end{table*}

Finally, we will explain why theoretical analysis is necessary for achieving the above benefits. In particular, theoretical analysis can provide rigorous guarantees, reveal insights into how and why EAs work, and establish general results that apply to broad classes of algorithms and problems, which cannot be obtained by experiments alone. At the same time, we will emphasize that theoretical analysis and empirical studies are complementary: theory often provides asymptotic or worst-case guarantees, while experiments are essential for estimating hidden constants, evaluating practical performance, and demonstrating effectiveness on typical instances.

\subsection{Understanding the Behavior of Evolutionary Algorithms}

\begin{figure}[t!]
    \centering
    \includegraphics[width=0.98\linewidth]{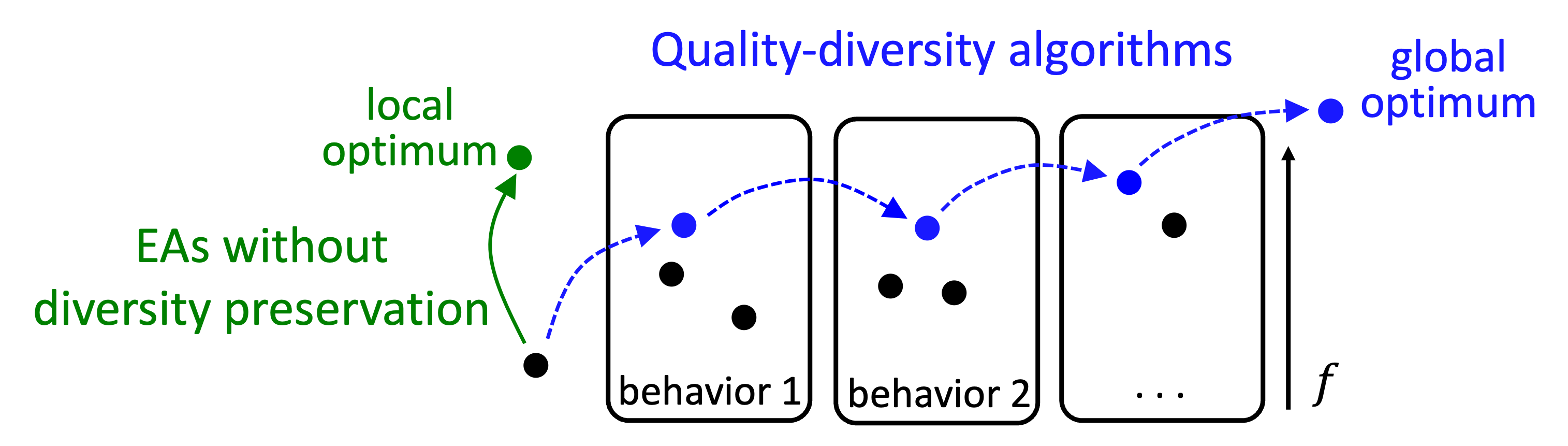}
    \caption{An intuitive illustration of why quality-diversity algorithms, which directly promote population diversity, can perform better: they search across varied behavior regions, creating stepping stones to high-performing solutions while avoiding being trapped in local optima.}
\label{fig:population}
\end{figure}

\subparagraph{Population} \quad In evolutionary computation, maintaining population diversity—i.e., differences among solutions in terms of genotype, phenotype, or fitness—is a common practice and is often crucial for the successful application of EAs. In~\cite{friedrich2009analysis,oliveto2019benefits,osuna2019runtime}, the effects of several diversity-preserving mechanisms, such as deterministic crowding, fitness sharing and clearing, are studied via rigorous running time analyses of the $(\mu+1)$-EA on TwoMax, a simple bimodal test function. The $(\mu+1)$-EA maintains a population of size $\mu$ and generates one offspring by mutation in each iteration. These studies prove that diversity can be highly beneficial: it reduces the expected time required to cover both optima of TwoMax from exponential to polynomial. The analyses reveal that diversity substantially enhances the global exploration capability of EAs by preserving alternative search directions, reducing the risk of losing promising genetic material, enabling the exploration of multiple basins of attraction, and helping populations escape from or avoid premature convergence. In~\cite{qian2024quality}, quality-diversity (QD) algorithms, a new class of EAs that promote population diversity more directly, are analyzed. These algorithms aim to find a set of solutions that are both high-performing and diverse. For two widely applicable NP-hard problem classes, namely monotone approximately submodular maximization under a size constraint and set cover, it is shown that the popular QD algorithm MAP-Elites~\cite{cully2015robots}, which maintains a map of high-performing solutions across cells in a behavior space, can achieve the asymptotically optimal polynomial-time approximation ratio. In contrast, the $(\mu+1)$-EA without any diversity-preserving mechanism requires exponential expected time on some instances. The analyses further reveal that the simultaneous search for high-performing solutions in diverse regions of the behavior space plays a key role in the success of QD algorithms. As shown in Fig.~\ref{fig:population}, such diversity provides stepping stones toward high-performing solutions in a region that may otherwise be difficult to discover when searching only in that region, where the algorithm may become trapped in local optima.

\begin{figure}[t!]
    \centering
    \includegraphics[width=0.5\linewidth]{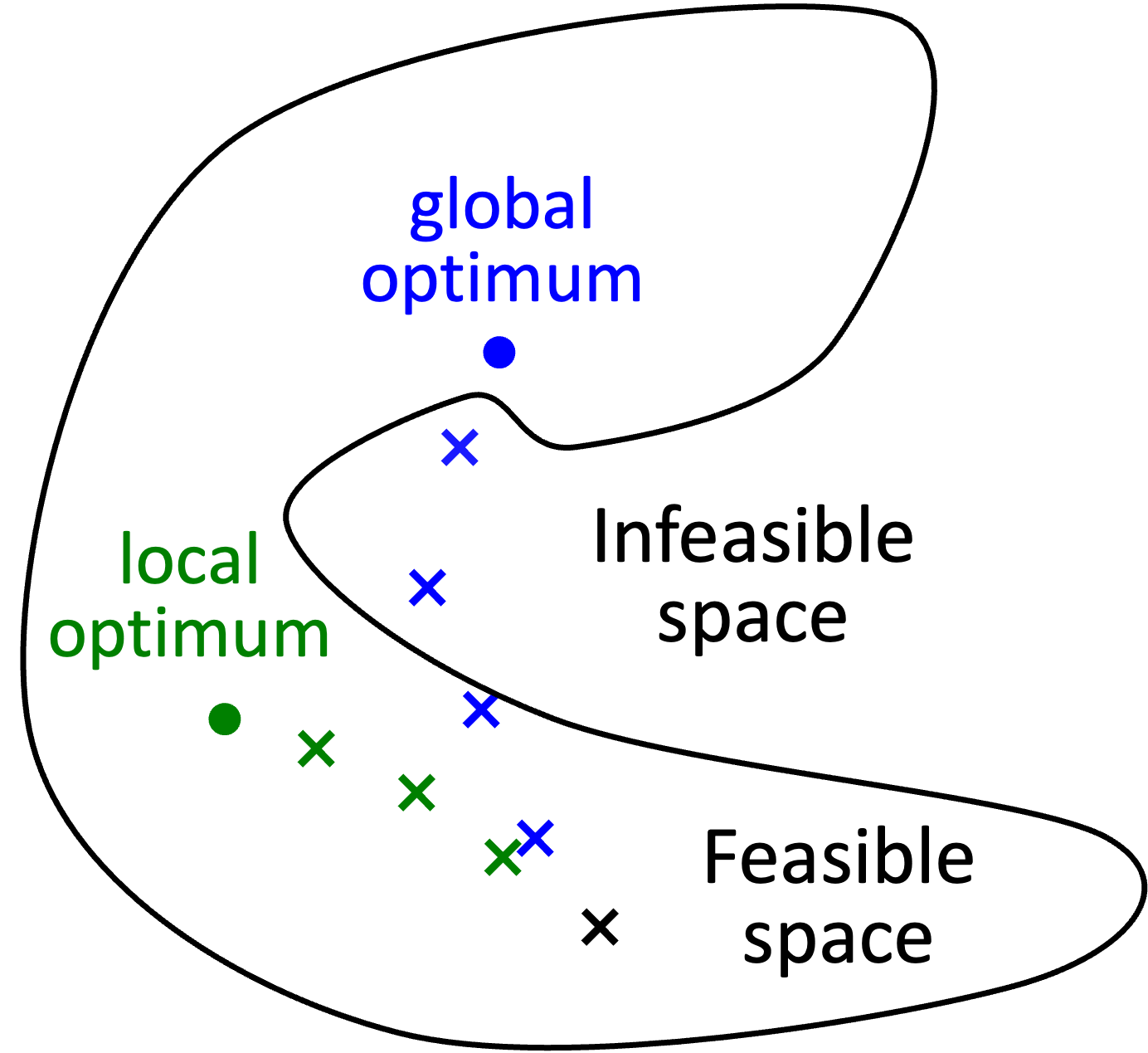}
    \caption{An intuitive illustration of why the bi-objective formulation for constrained optimization can perform better: it preserves diversity by retaining infeasible yet high-objective-value solutions, thereby providing shortcuts (blue $\times$) through infeasible regions toward high-quality feasible solutions while avoiding local optima.}
\label{fig:constraints}
\end{figure}

\subparagraph{Constraint handling} \quad In real-world optimization problems, constraints are often present and must be satisfied by the output solutions. The goal is therefore to find a feasible solution that optimizes the objective, where a solution is feasible if it satisfies all constraints and infeasible otherwise. Consequently, constraint handling is a key issue when EAs are applied to constrained optimization. A common strategy is the penalty function method, which transforms the original constrained problem into an unconstrained one by penalizing the fitness of infeasible solutions according to their degree of constraint violation. Another useful strategy is to reformulate the constrained problem as a bi-objective optimization problem, where the original objective is optimized while the degree of constraint violation is treated as an explicit objective to be minimized; MOEAs can then be applied to the resulting problem. In~\cite{neumann-nc06-mst-easier}, it was shown that, for the minimum spanning tree problem—minimizing the sum of edge weights under the constraint that the selected edges form a single connected component—the expected running time of GSEMO is 
$O(mn(n +\log w_{\max}))$ when the number of connected components is treated as an additional minimization objective. This can improve upon the $O(m^2(\log n+\log w_{\max}))$ running time of the (1+1)-EA using a penalty function method, for example when $m \in \Theta(n^2)$, where $m$ and $n$ denote the number of edges and nodes, respectively, and $w_{\max}$ denotes the maximum edge weight. Further theoretical evidence for the advantage of treating constraint violation as an additional minimization objective over penalty-based methods has been established for problems such as set cover~\cite{friedrich-ecj10-cover}, minimum cut~\cite{neumann-algo11-cut}, and minimum cost coverage~\cite{qian-ijcai15}. The underlying reason revealed by these analyses is that this bi-objective formulation better preserves population diversity: a solution with a larger constraint violation may nevertheless have a better value on the original objective, making it incomparable with more feasible but lower-quality solutions and retained in the population. This may provide a shortcut through the infeasible region toward high-quality feasible solutions while avoiding local optima, as shown in Fig.~\ref{fig:constraints}.

\subparagraph{Parent selection} \quad In each iteration of an EA, parent selection is the first step. In~\cite{osuna2020diversity}, the authors studied how diversity-based parent selection can improve the efficiency of MOEAs. They considered parent selection mechanisms that favor individuals located in sparse or underexplored regions of the current population’s Pareto-front approximation for offspring reproduction. For SEMO on two bi-objective benchmark problems, OneMinMax and LOTZ, they proved that the expected running time required to cover the Pareto front can be reduced by a factor of $n$ compared with standard uniform parent selection, where $n$ denotes the problem size. The key insight is that, in multi-objective optimization, progress may be slowed if the algorithm repeatedly selects parents from already well-covered regions while extreme points or sparsely populated regions remain underexplored. By biasing parent selection toward diverse or isolated individuals, the algorithm better balances search effort across the objective space, maintains a more even spread of solutions, and accelerates the construction of the complete Pareto front.

\begin{figure}[t!]
    \centering
    \includegraphics[width=0.5\linewidth]{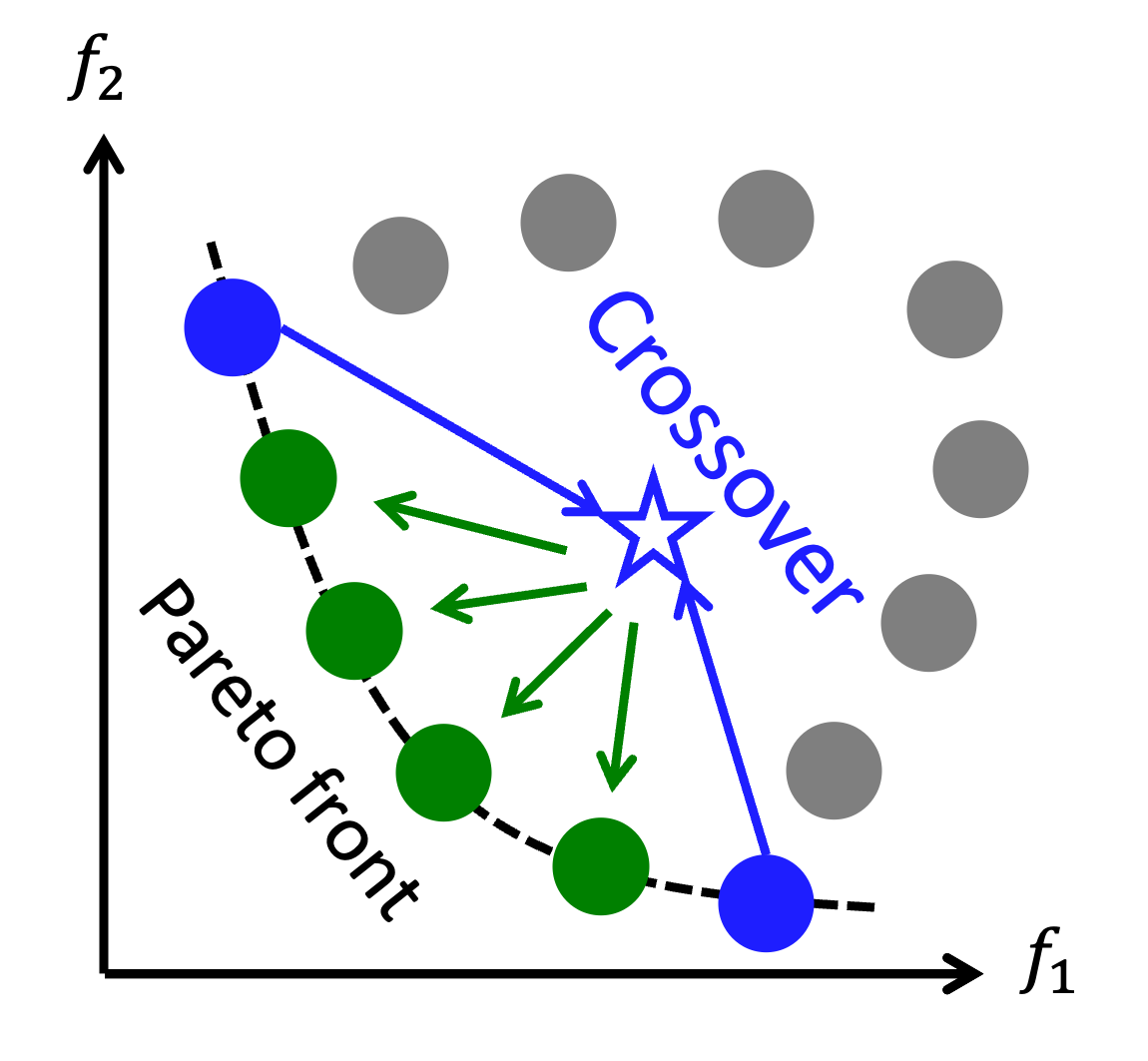}
    \caption{An intuitive illustration of why crossover can improve MOEAs: it accelerates Pareto-front coverage by recombining diverse Pareto-optimal solutions already discovered.}
\label{fig:crossover}
\end{figure}

\subparagraph{Crossover} \quad After parent selection, the selected parents are used to generate offspring, typically through crossover and mutation. Inspired by chromosome exchange in sexual reproduction, crossover operators—a characteristic feature of EAs—take two or more individuals from the current population and recombine them to form new solutions. Although crossover is widely used in practice, its usefulness was long unclear. Jansen and Wegener~\cite{jansen2002analysis} provided one of the first rigorous proofs that crossover can yield a running time advantage in EAs, rather than serving merely as a heuristic operator. In particular, they showed that, for an artificially designed pseudo-Boolean optimization problem called Jump, the expected time to find the optimum can be reduced from super-polynomial to polynomial by using crossover. Here, the Jump benchmark has a local optimum consisting of search points with $n-k$ one-bits, while the global optimum is the all-ones string. The gap size $k$ specifies the width of the fitness valley between this local optimum and the global optimum. The key insight is that mutation alone can become trapped in local optima and must flip many bits simultaneously to cross a large fitness valley and reach the global optimum, an event with very small probability that leads to super-polynomial expected running time. In contrast, crossover can then recombine useful genetic materials discovered independently by different individuals, and assemble the global optimum. Thus, crossover is helpful because it enables the efficient combination of complementary partial solutions maintained in the population, providing a search capability that mutation-only algorithms may lack. Doerr et al.~\cite{doerr2012crossover} gave the first theoretical analysis proving the usefulness of crossover for a non-artificial problem. Specifically, they showed that, for a natural EA solving the all-pairs shortest path problem, crossover can improve the expected running time by a factor of $O(n^{0.5-\epsilon})$, where $n$ is the number of vertices of the input graph, and $\epsilon>0$. The reason is that mutation typically extends or modifies paths only locally, so constructing long shortest paths may require many incremental improvements. Crossover, by contrast, can recombine independently discovered partial shortest paths into better complete paths, thereby accelerating the propagation of useful path information through the population. The usefulness of crossover has also been established for MOEAs. Qian et al.~\cite{Qian13} proved that, for SEMO/GSEMO on two benchmark multi-objective problems, LOTZ and COCZ, crossover can reduce the expected time by a factor of $n$ required to cover the Pareto front. Their analysis shows that crossover accelerates the filling of the Pareto front by recombining diverse Pareto-optimal solutions that have already been found, as shown in Fig.~\ref{fig:crossover}. This mechanism is specific to multi-objective optimization, where the Pareto front naturally provides a set of diverse high-quality solutions to be recombined. The advantage of crossover has further been proved for the popular MOEA NSGA-II~\cite{deb-tec02-nsgaii}. It yields a polynomial running time gap on the OneJumpZeroJump benchmark, a bi-objective version of the Jump benchmark~\cite{doerr2023crossover}, and an exponential gap on the multi-objective royal road problem~\cite{dang2023crossover}.

\subparagraph{Archive} \quad In the MOEA area, there has recently been a growing trend toward using an archive to store non-dominated solutions generated during the search~\cite{li2023multi}. A major motivation for this practice is that the evolutionary population in MOEAs may fail to preserve all high-quality solutions found so far, even with elitist population update. During the evolutionary process, the number of generated non-dominated solutions may exceed the population capacity. Consequently, population truncation must be performed to remove excess non-dominated solutions, for example according to their crowding levels in the population. However, due to the dynamic nature of the search, the population may later accept new solutions that are non-dominated with respect to the current population but dominated by solutions that were previously discarded; this may happen, for instance, when certain regions of the objective space become sparse again. As a result, MOEAs may terminate with a final population containing many suboptimal, i.e., globally dominated, solutions. In~\cite{bian2024archive}, the benefit of using an archive was theoretically demonstrated for the first time, showing that archives can bring speed-ups for MOEAs. Specifically, for two well-established MOEAs, NSGA-II~\cite{deb-tec02-nsgaii} and SMS-EMOA~\cite{beume2007sms}, on two commonly studied problems, OneMinMax and LOTZ, using an archive yields a $\Theta(n)$-factor acceleration in expected running time. The reason is that an archive storing all generated non-dominated solutions prevents the loss of Pareto-optimal solutions, allowing the algorithms to focus on discovering new Pareto-optimal solutions while maintaining only a small working population, thereby speeding up the search process. However, using a small population together with an archive also carries a potential risk: some promising non-dominated solutions discovered by an MOEA may be removed from the population because of the limited population size, preventing the algorithm from further exploiting them. Fortunately, it has been shown in~\cite{ren2026not} that archive reuse—e.g., randomly selecting archive solutions with some probability to generate offspring—can revisit such discarded solutions and retain the benefits of archive-based search. For example, for SMS-EMOA solving OneJumpZeroJump, using an archive without reuse leads to an exponential expected running time of $n^{\Omega(n)}$, whereas archive reuse achieves an expected running time of $O(\mu n^k)$, where $n$ denotes the problem size, $k$ denotes the parameter of OneJumpZeroJump, and $\mu$ denotes the population size. The latter still guarantees a speed-up by a factor of $\Theta(n)$ compared with not using an archive.

\subsection{Guiding the Design of Evolutionary Algorithms}

\begin{figure}[t!]
    \centering
    \includegraphics[width=0.98\linewidth]{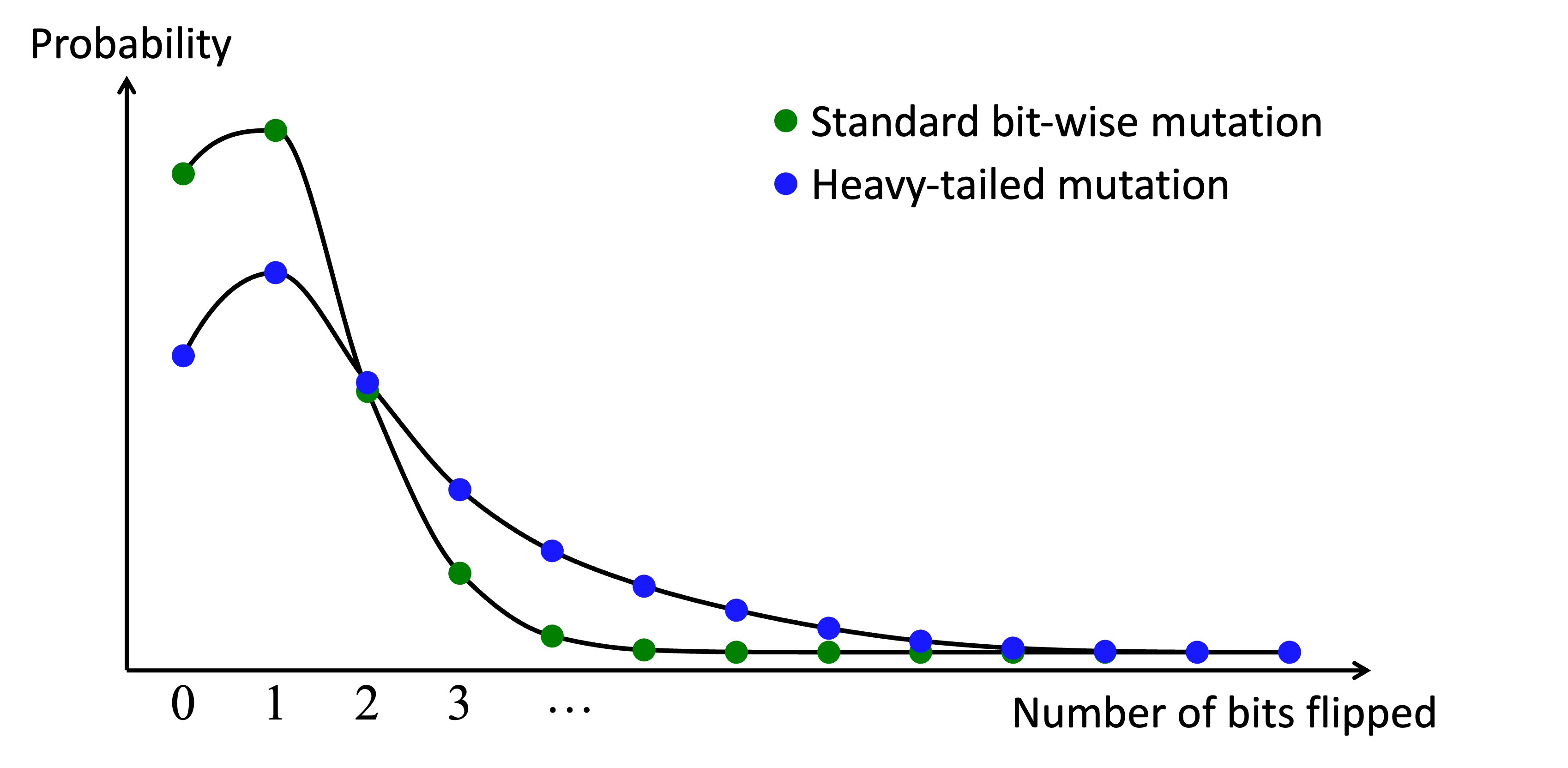}
    \caption{An intuitive illustration of why heavy-tailed mutation can outperform standard bit-wise mutation: it reduces small-flip probabilities and assigns more probability to larger flips, enabling jumps that help escape local optima.}
\label{fig:mutation}
\end{figure}

\subparagraph{Mutation} \quad As introduced earlier, mutation is another core reproduction operator in EAs for generating offspring solutions. It simulates genetic alterations in biological mutation by randomly modifying a solution to produce a new one. For pseudo-Boolean optimization, bit-wise mutation with rate $1/n$ is generally considered the standard choice, where $n$ denotes the problem size, i.e., the solution length. By rigorously analyzing the performance of the (1+1)-EA on the Jump benchmark with gap size $k$, Doerr et al.~\cite{doerr2017fast} showed that $k/n$ is essentially the optimal mutation rate, which is much larger than the conventional choice $1/n$. Moreover, even a small deviation from this optimal rate can lead to a substantial increase in the expected running time. This implies that choosing the right mutation rate requires knowledge of $k$, namely, the number of bits that must be flipped simultaneously to cross the fitness valley and escape the local optimum. To address this issue, they introduced the heavy-tailed mutation operator, which first samples $\alpha \in \{1,2,\ldots,n/2\}$ from a power-law distribution with parameter $\beta>1$, i.e., $P(\alpha)=(\sum^{n/2}_{i=1}i^{-\beta})^{-1} \alpha^{-\beta}$, and then performs bit-wise mutation with mutation rate $\alpha/n$. With this operator, the (1+1)-EA can handle the Jump problem for all values of $k$, losing only a small polynomial factor $O(k^{\beta-0.5})$ compared with the (1+1)-EA using the optimal mutation rate $k/n$. The working principle of heavy-tailed mutation is to slightly reduce the probability of flipping a small number of bits, and redistribute the remaining probability mass across larger $m$-bit flips according to a power law, as shown in Fig.~\ref{fig:mutation}. This increases the probability of a $m$-bit flip from roughly $1/(em!)$ under standard bit-wise mutation to roughly $m^{-\beta}$, thereby enabling large jumps that help the algorithm escape local optima. This theoretical finding echoes empirical studies in continuous optimization~\cite{yao1999evolutionary}, and has inspired the design of more effective EAs using heavy-tailed mutation, including POSS for sparse regression~\cite{wu2018dynamic}, the $(1+(\lambda,\lambda))$ genetic algorithm for optimizing the OneMax benchmark~\cite{antipov2020fast}, NSGA-II for OneJumpZeroJump~\cite{doerr2023ojzj}, and SMS-EMOA for the many-objective counterpart of OneJumpZeroJump~\cite{zheng2024sms}.

\subparagraph{Fitness evaluation} \quad After generating offspring solutions via crossover and mutation, EAs evaluate their fitness—typically through objective-function evaluation—to assess solution quality. However, as introduced before, optimization in practice is often performed in noisy environments, where fitness evaluations may be inaccurate. A natural strategy for handling random noise is reevaluation: whenever the fitness of a solution is needed, the EA performs an independent evaluation, regardless of whether the solution has been evaluated before. That is, not only newly generated offspring but also the solutions in the current population are reevaluated in every iteration of the EA. In this way, fitness values are smoothed, which may appear beneficial for noisy optimization. However, reevaluation has been theoretically shown to be potentially harmful~\cite{qian2018analyzing}. For the (1+1)-EA solving the OneMax problem under one-bit noise, Qian et al.~\cite{qian2018analyzing} proved that, without any noise-handling strategy, the maximum noise level—characterized by the probability that noise occurs—allowing polynomial expected running time is $1-1/\Theta(poly(n))$, where $poly(n)$ denotes an arbitrary polynomial in $n$. In contrast, using reevaluation reduces the noise-tolerant level to only $\Theta(\log n/n)$~\cite{droste2004analysis}. The reason is that, during evolutionary optimization, most improvements made in a single generation are small. With reevaluation, both parent and offspring solutions are independently evaluated in each iteration and are therefore subject to noise. Consequently, a substantial fraction of apparent improvements may be spurious: a worse solution may appear to have higher fitness and survive, replacing a truly better solution whose evaluated fitness is lower due to noise. This may mislead the search direction of EAs and slow down their optimization efficiency. Further theoretical evidence for the harmfulness of reevaluation includes the (1+1)-EA optimizing the LeadingOnes benchmark under one-bit or bit-wise noise~\cite{antipov2025evolutionary}, SEMO optimizing the bi-objective benchmark OneMinMax under one-bit noise~\cite{dinot2023runtime}, as well as SEMO and GSEMO optimizing LOTZ under bit-wise noise~\cite{qiu2027reevaluation}. Qian et al.~\cite{qian2018analyzing} further proved that threshold selection can provide robustness against noise, increasing the maximum noise-tolerant level to 1 for the (1+1)-EA on OneMax under one-bit noise. Under threshold selection, an EA accepts an offspring solution only if its fitness exceeds that of the parent by at least a prescribed threshold. This reduces the risk of accepting a poor solution or discarding a good one, and filters out false progress caused by noise. Inspired by this theoretical insight, Qian et al.~\cite{qian2017subset} developed a new MOEA, called PONSS, for solving the subset selection problem under noise. In this problem, the goal is to select at most $k$ items from a ground set so as to maximize a given objective function. PONSS incorporates threshold selection into the dominance relation. Specifically, under multiplicative noise, where the noisy fitness lies within a factor of $(1 \pm \epsilon)$ of the true fitness, one subset weakly dominates another in PONSS only if, in addition to having no larger size, its noisy fitness is larger by at least a factor of $(1+\epsilon)/(1-\epsilon)$, where $\epsilon>0$. This contrasts with standard selection, which requires only that the noisy fitness be larger. 
Qian et al.~\cite{qian2017subset} proved that PONSS achieves an approximation ratio significantly better than that of the greedy algorithm~\cite{horel2016maximization}. In particular, for submodular objective functions and constant $\epsilon$, PONSS attains a constant approximation ratio, whereas the greedy algorithm guarantees only a $\Theta(1/k)$ approximation ratio. Empirical results on the applications of influence maximization and sparse regression further demonstrate that PONSS achieves clearly superior performance.

\begin{figure}[t!]
    \centering
    \includegraphics[width=0.8\linewidth]{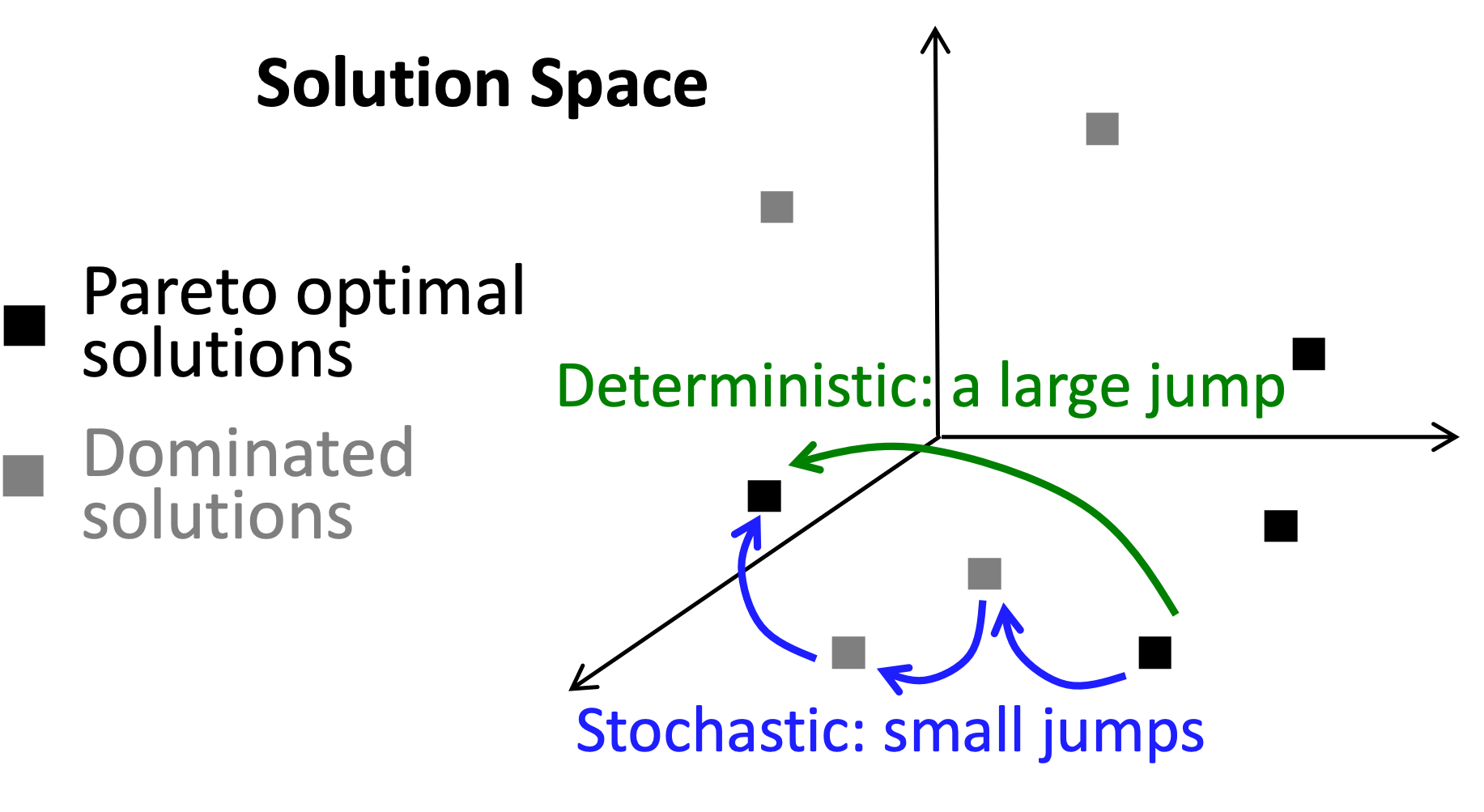}
    \caption{An intuitive illustration of why stochastic population update can improve MOEAs: it allows inferior solutions to be retained in the population, enabling the search to traverse inferior regions around Pareto-optimal solutions more easily through a series of small jumps, whereas deterministic update may require a large jump.}
\label{fig:population-update}
\end{figure}

\subparagraph{Population update} \quad After fitness evaluation, EAs update the population to preserve a well-distributed set of high-quality solutions, thereby simulating natural selection. A prominent feature of population update in many MOEAs, such as NSGA-II~\cite{deb-tec02-nsgaii}, SMS-EMOA~\cite{beume2007sms}, MOEA/D~\cite{zhang2007moea}, and NSGA-III~\cite{deb2014nsgaiii}, is its deterministic nature. Specifically, the next-generation population is formed by selecting the best solutions from the union of the current population and the newly generated offspring, regardless of the particular selection criterion used, such as non-dominated sorting~\cite{goldberg1989genetic}, crowding distance~\cite{deb-tec02-nsgaii}, scalarizing functions~\cite{zhang2007moea}, or quality indicators~\cite{zitzler2004indicator}. This practice may be motivated by the common belief that a population consisting of the best solutions found so far is more likely to generate even better solutions. This widely adopted practice of deterministic population update in MOEAs was theoretically challenged for the first time in~\cite{bian23stochastic}. Bian et al.~\cite{bian23stochastic} analytically showed that stochastic population update can benefit the search process of MOEAs, demonstrating the advantage of introducing randomness into population update. Specifically, they proved that the expected running time of SMS-EMOA and NSGA-II on OneJumpZeroJump and the bi-objective royal road problem can be reduced exponentially by replacing the deterministic population update mechanism with a stochastic one. Their stochastic population update mechanism is simple: it first randomly selects a subset from the union of the current population and the offspring solution(s), and then removes the worst solution(s) from this subset. The remaining solutions in the selected subset, together with the unselected solutions, form the next-generation population. In this way, unselected inferior solutions may survive, giving the algorithm a chance to retain solutions that would otherwise be discarded under a purely deterministic update. Intuitively, stochastic population update is beneficial because the injected randomness allows the evolutionary search to proceed through inferior regions that are close to Pareto-optimal regions. This can make the search easier than in the original deterministic, greedy procedure, where reaching the optimal regions may require larger jumps. A simple illustration is shown in Fig.~\ref{fig:population-update}. The benefits of stochastic population update have been further confirmed in additional settings, including SMS-EMOA and NSGA-III solving the many-objective counterpart of OneJumpZeroJump~\cite{zheng2024sms,opris2025first}. This theoretical finding can inspire the design of non-elitist MOEAs, especially those capable of escaping local optima more easily, which has recently been shown to be a major challenge for existing MOEAs~\cite{li2023moeas}. Indeed, it has motivated further non-elitist mechanisms for MOEAs, such as an aging method, in which the age of each solution is increased by 1 in every generation and solutions are excluded from population updates until their age reaches a prescribed threshold~\cite{li2025scalable}; and a dual-population method that decouples exploration and exploitation, where one population for exploitation preserves the non-dominated solutions generated so far, while another population for exploration adopts the aging method~\cite{jiang2026exploration}.

\subsection{Developing Evolutionary Algorithms with Theoretical Guarantees}

Many effective EAs have been developed to solve a wide range of complex real-world optimization problems. To demonstrate their strong performance, we typically report empirical results on selected problem instances and compare them with those of other algorithms. However, this empirical approach raises an important question: how will the algorithm perform on untested problem instances? For a given problem, the number of possible instances may be infinite, making it impossible to evaluate an algorithm on every instance. Theoretical analysis provides a way to address this issue. Through such analysis, we can develop EAs with theoretical guarantees, often in the form of bounded approximation guarantees, which ensure the worst-case performance of the algorithm. As introduced before, an $\alpha$-approximation guarantee for a maximization problem means that, for any problem instance, the objective value of the solution returned by the algorithm is at least $\alpha$ times the optimal value, where $\alpha \in [0,1]$. Therefore, if an algorithm has a theoretical guarantee, its application is more reliable: users can trust its performance even on previously unseen cases.

In this section, we use EAs with theoretical guarantees for the general \textbf{subset selection} problem as an illustrative example. Subset selection aims to select a limited number of items from $V=\{v_1,v_2,\ldots,v_n\}$ to optimize a given objective function $f: 2^V \rightarrow \mathbb{R}$. Formally, it can be formulated as
\begin{equation}
\begin{aligned}\label{eq:subsetsel}
\mathop{\max}\nolimits_{\bm{x} \in \{0,1\}^n} f(\bm{x}) \quad \text{s.t.}\quad |\bm{x}|\leq k,
\end{aligned}
\end{equation}
where $k$ is a given budget, and $\bm{x} \in \{0,1\}^n$ represents a subset of $V$: $x_i=1$ if $v_i$ is selected, and $x_i=0$ otherwise. This problem is NP-hard in general and has a wide range of applications, including, but not limited to, sparse regression, influence maximization, document summarization, and sensor placement.

Inspired by theoretical results demonstrating the benefit of using bi-objective optimization to handle constraints, as introduced earlier, the POSS algorithm was proposed~\cite{friedrich2015maximizing,qian.nips15}. POSS reformulates the original constrained problem in Eq.~(\ref{eq:subsetsel}) as the following bi-objective optimization problem:
\begin{equation}
\begin{aligned}\label{def-CO-BO}
\mathop{\max}\nolimits_{\bm{x} \in \{0,1\}^n} \quad  (f(\bm{x}),-|\bm{x}|),
\end{aligned}
\end{equation}
that is, it simultaneously maximizes the original objective $f(\bm{x})$ and minimizes the subset size $|\bm{x}|=\sum^n_{i=1} x_i$. POSS employs the simple MOEA GSEMO~\cite{LaumannsTEC04} to solve the bi-objective problem in Eq.~(\ref{def-CO-BO}). Starting from the initial solution representing the empty set, POSS iteratively improves the quality of the solutions in the population $P$. In each iteration, a parent solution $\bm{x}$ is selected uniformly at random from $P$ and used to generate an offspring solution $\bm{x}'$ by bit-wise mutation, where each bit of $\bm{x}$ is flipped independently with probability $1/n$. The newly generated solution $\bm{x}'$ is then used to update $P$. If $\bm{x}'$ is not dominated by any solution in $P$, it is added to $P$, and any existing solutions weakly dominated by $\bm{x}'$ are removed. When POSS terminates, the best feasible solution with respect to the original problem, i.e., $\arg\max_{\bm{x}\in P, |\bm{x}| \leq k} f(\bm{x})$, is selected from the final population $P$ as the output.

POSS can achieve the best-known polynomial-time approximation guarantees for subset selection. When the objective function $f$ is monotone submodular, POSS achieves an approximation ratio of $1-1/e$~\cite{friedrich2015maximizing}, which is optimal~\cite{nemhauser1978best}. When $f$ is monotone approximately submodular, it achieves an approximation ratio of $1-e^{-\gamma}$~\cite{qian.nips15}, which is also optimal~\cite{harshaw2019submodular}. Here, $\gamma$ denotes the submodularity ratio, which characterizes how close $f$ is to being submodular. Even when $f$ is non-monotone, POSS can achieve the approximation guarantee $f(\bm{x}) \geq (1-1/e)\cdot (\mathrm{OPT}-k\epsilon)$, where $\mathrm{OPT}$ denotes the optimal function value and $\epsilon\geq 0$ captures the degree of approximate monotonicity of $f$~\cite{qian2019maximizing}. This guarantee also matches the best-known result~\cite{krause2008near}. With slight modifications, POSS can also achieve good polynomial-time approximation guarantees for several variants of subset selection, including subset selection with more complex constraints, such as general cost constraints~\cite{qian2017cost}, partition matroid constraints~\cite{do2020maximizing}, and chance constraints~\cite{neumann2024optimizing}; multiset selection~\cite{qian2018multiset}; $k$-subsets selection~\cite{qian2018constrained}; and sequence selection~\cite{qian2023multi}.

To handle large-scale applications of subset selection, several accelerated variants of POSS have been developed. These include variants using advanced mechanisms such as biased selection~\cite{crawford2021faster} and sliding-window selection~\cite{neumann2023fast}, as well as parallel and distributed methods. The parallel method generates, in each iteration, as many offspring solutions as the number of available processors~\cite{qian2016parallel}, whereas the distributed method employs a divide-and-conquer strategy: it partitions the data set across multiple machines and runs POSS on each machine in parallel~\cite{qian2018distributed}. All these variants still enjoy good approximation guarantees, albeit with a small loss.

For subset selection, there are many practical situations in which objective evaluation can be noisy. As introduced earlier, inspired by theoretical results demonstrating the benefit of threshold selection for handling noise, Qian et al.~\cite{qian2017subset} incorporated this strategy into POSS, leading to the PONSS algorithm. Under multiplicative noise, where the noisy objective value lies within a factor of $(1 \pm \epsilon)$ of the true objective value, PONSS achieves an approximation ratio of $\frac{1-\epsilon}{1+\epsilon}(1-e^{-\gamma})$, which is significantly better than that of the greedy algorithm~\cite{horel2016maximization}.

\begin{table*}[t!]
\centering
\caption{Approximation guarantees achieved by POSS and its variants for several representative subset selection problems, where $\gamma$ and $\alpha$ measure the degree to which a general set function satisfies submodularity in different ways, and $\epsilon >0$.}
\label{tab:subset}
\begin{tabular}{m{4cm}|m{9cm}|c}
\hline
Subset selection problem & Approximation guarantees  & References \\
\hline
Original subset selection & $1-1/e$ for monotone submodular  objective functions and $1-e^{-\gamma}$ for monotone approximately submodular objective functions; both are optimal polynomial-time approximation guarantees  & \cite{friedrich2015maximizing,qian.nips15} \\ \hline
Noisy subset selection & $\frac{1-\epsilon}{1+\epsilon}(1-e^{-\gamma})$ under multiplicative noise, which is significantly better than the guarantee of the greedy algorithm  & \cite{qian2017subset} \\ \hline
Dynamic subset selection & $(\alpha/2)(1-e^{-\alpha})$ under general cost constraints, whereas the greedy algorithm can have arbitrarily poor guarantees; and $1/2-\epsilon/(4n)$ for result diversification, outperforming local search & \cite{roostapour2022pareto,qian2022result} \\ \hline
\end{tabular}
\end{table*}

In real-world applications of subset selection, the budget $k$ in the general cost constraint $c(\bm{x}) \leq k$, where $c(\cdot)$ denotes a cost function, may change over time as available resources vary. It has been theoretically shown~\cite{roostapour2022pareto,bian2021fast,liu2024biased} that, whether $k$ decreases or increases, POSS can quickly maintain a good approximation ratio. In contrast, the greedy algorithm may attain arbitrarily poor approximation ratios during a sequence of dynamic changes~\cite{roostapour2022pareto}. For the application of result diversification, which requires the selected subset to have both high ``quality" and high ``diversity", the objective function is typically a linear combination of quality and diversity and may change dynamically. Under the more general matroid constraint, POSS can maintain the asymptotically optimal approximation ratio $1/2-\epsilon/(4n)$, where $\epsilon>0$, in polynomial running time~\cite{qian2022result}. This demonstrates the superiority of EAs over local search, which has been shown to maintain only a 1/3-approximation ratio for a specific dynamic version of result diversification~\cite{borodin2017max}.

Table~\ref{tab:subset} summarizes the approximation guarantees achieved by POSS and its variants for several representative subset selection problems introduced above. The POSS algorithm and its variants with theoretical guarantees have been successfully applied to various subset selection applications, including unsupervised feature selection~\cite{feng2019feature}, human-assisted learning~\cite{liu2023human}, peptide vaccine design~\cite{liu2024peptide}, migrant resettlement~\cite{liu2024migrant}, solution selection in MOEAs~\cite{gu2024subset}, and clustering~\cite{qian2024can}. These algorithms not only provide good approximation guarantees but also demonstrate strong empirical performance in practice.

\subsection{Theory vs. Experiments}

So far, we have shown how theory can help us understand the behavior of EAs, guide their design, and develop EAs with theoretical guarantees, using illustrative examples that cover different components of EAs. One can also observe that these theoretical findings are mainly obtained through running time analysis. This naturally raises the question: why do we need theoretical analysis, given that the running time complexity of EAs can also be estimated experimentally, for example, by running an EA independently 1000 times and using the average number of fitness evaluations needed to find the optimum as an estimate of its expected running time?

The reason is that theoretical analysis provides rigorous guarantees on the correctness of the results. Moreover, proofs often reveal insights into how and why algorithms work. For example, as discussed earlier, theory can explain how crossover accelerates the coverage of the Pareto front in MOEAs~\cite{Qian13,doerr2023crossover,dang2023crossover}, why heavy-tailed mutation can be more robust than standard bit-wise mutation~\cite{doerr2017fast}, and how stochastic population update can outperform deterministic population update in MOEAs~\cite{bian23stochastic}. Furthermore, many results, especially those concerning an entire algorithm or problem class, can only be obtained theoretically. For instance, POSS, an EA with theoretical guarantees developed for subset selection, achieves the best-known polynomial-time approximation guarantee $1-e^{-\gamma}$ when the objective functions are monotone approximately submodular~\cite{qian.nips15}. This result holds for any subset selection application with a monotone approximately submodular objective function, any problem size $n$, and any budget $k$. Such a general guarantee can only be derived through theoretical analysis, since the number of possible cases is infinite and it is impossible to conduct experiments for each of them.

Theory also has limitations: it is often very difficult to obtain. In fact, theory and experiments are complementary. When theoretical analysis is difficult, experiments can provide valuable evidence and intuition. Even when theoretical results are available, experiments are still necessary. For example, theoretical analysis often yields asymptotic running time complexities, whereas experiments can help estimate the hidden constants. Another example concerns EAs with theoretical guarantees, which only characterize worst-case performance. If an EA performs close to its worst-case bound in most practical instances, then such performance would still be unsatisfactory. Therefore, experiments are needed to demonstrate that the EA performs well on typical instances, often much better than what is guaranteed in the worst case. Ultimately, theoretical guarantees and empirical evaluation together can lead to strong EAs: algorithms that perform reasonably well in the worst case and very well in typical cases.

\section{Theory of Evolutionary Computation: Future Directions}

\begin{figure*}[t!]
    \centering
    \includegraphics[width=\linewidth]{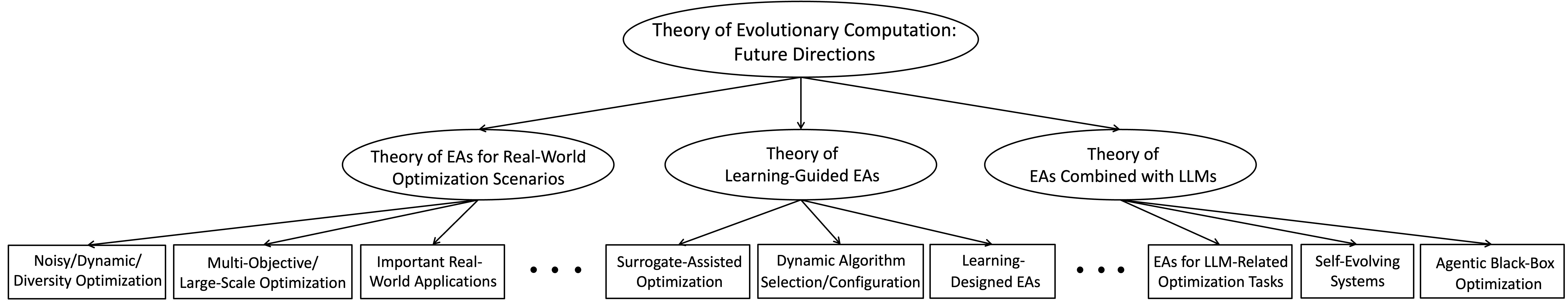}
    \caption{A treemap that hierarchically organizes future directions in the theory of evolutionary computation.}
\label{fig:future}
\end{figure*}

Although a series of theoretical results on EAs has been established as described above, the theory still lags behind their applications. Theoretical analysis of EAs will remain a long-term and important research direction in evolutionary computation. In particular, more running time analyses of EAs in real-world optimization scenarios are needed, including noisy, dynamic, multi-objective, large-scale, and diversity optimization settings. Running time analyses of EAs for important real-world applications are also appealing, such as evolutionary optimization for neural networks~\cite{FischerLW23,FischerWW24,lv2025runtime,Lv2026}. Two other interesting future directions are the theory of learning-guided EAs and EAs combined with LLMs, which will be introduced below. Fig.~\ref{fig:future} presents a treemap of future directions in the theory of evolutionary computation.

\subsection{Theory of Learning-Guided EAs}

A recent trend in evolutionary computation is to combine EAs with machine learning. Although EAs have achieved many successful applications, their efficiency faces major challenges, as real-world optimization problems are becoming increasingly complex. For example, the number of variables to be optimized can be very large, and objective evaluations may incur very high computational costs. Recently, there has been growing interest in improving the efficiency of EAs by learning from previously collected data or from data accumulated during the execution of algorithms. Examples include learning surrogate models of objective functions~\cite{HaoZLZ20,XueTHQ24}, effective search spaces~\cite{DBLP:conf/nips/Song0H022,DBLP:conf/nips/Wang0LH024}, selections of suitable algorithms~\cite{he2025train}, efficient parameter configurations of algorithms~\cite{AdriaensenBSAELH22,xue2022multi}, advanced algorithmic components~\cite{lange2023discoveringga}, and even entire algorithms in an end-to-end fashion~\cite{chen2022towards,song2025reinforced}.

There have been some preliminary attempts to develop theory for this direction. In surrogate-assisted EAs, a surrogate model is learned to approximate the unknown objective function and is then used to reduce the evaluation cost during the evolutionary process. Zhang et al.\cite{zhang2022running} theoretically analyzed the influence of preselection surrogates\cite{HaoZLZ20}, which first expand the number of candidate offspring solutions and then use the surrogate model to filter out unpromising ones before real fitness evaluation. They analyzed the running time of the (1+1)-EA using two typical types of preselection surrogates for solving the OneMax and LeadingOnes problems, showing that the expected running time can be significantly reduced when the surrogate model is sufficiently accurate and properly used.

Offline optimization~\cite{XueTHQ24} provides another way of using surrogate models. Instead of interacting with the objective function online, it aims to infer promising candidate solutions solely from offline historical evaluations, for example, by learning a surrogate model from the offline data and optimizing the learned surrogate. Thus, offline optimization can eliminate the need for additional evaluation budgets, making it attractive when acquiring new evaluations is expensive, time-consuming, or even risky. However, without the opportunity to correct poor decisions through new evaluations, key questions arise: what type of prediction accuracy is required, and where must the learned surrogate be accurate for optimization to succeed? Most existing offline optimization methods focus on surrogate learning via pointwise regression, where a model is trained to approximate the unknown objective function by minimizing the mean squared error on the offline dataset. However, the goal of offline optimization is not to accurately predict function values over the entire solution space, but to identify solutions with the highest true objective values. Therefore, ranking-based objectives, which minimize ranking error, have been introduced for surrogate learning and have been shown to provide tighter generalization guarantees than regression-based objectives~\cite{TanXLsWWFQ25,lyu2026learnability}. Furthermore, the well-known Probably Approximately Correct (PAC) learnability framework has been shown to be insufficient for offline optimization~\cite{balkanski2022limitations}, because the optimal region may remain poorly learned even when most other regions are well learned. Recently, Qian et al.~\cite{qian2026rethinking} proposed algorithm-dependent learnability, which requires accuracy only along the optimizer’s trajectory. They proved that this condition is sufficient in representative settings, including greedy and local search for offline submodular maximization and projected gradient descent for offline convex minimization. Motivated by this notion, they formalized a trajectory-learning framework and proposed a new trajectory-based offline optimization method, which achieves the best average performance among 25 existing methods. 

In~\cite{goldman2016runtime,schmidbauer2025empirical}, the running time complexity of EAs using linkage learning was analyzed. Linkage learning progressively identifies dependencies among decision variables during the execution of the algorithm and exploits this information in the variation operators, so that strongly interacting variables are modified or recombined jointly. Bounds on the expected running time of a specific linkage-learning-based EA, the Parameter-less Population Pyramid, were derived for several benchmark functions, including linear functions, LeadingOnes, concatenated traps, and H-IFF, demonstrating the effectiveness of linkage learning.

Dynamic algorithm configuration has also received growing interest. It dynamically adjusts an algorithm’s parameter configuration during the optimization process by formulating the problem as a contextual Markov decision process and solving it via reinforcement learning (RL)~\cite{AdriaensenBSAELH22,xue2022multi}. There have been some attempts to theoretically analyze dynamic algorithm configuration, often referred to as RL hyper-heuristics (RLHHs). RLHHs use RL to automatically select, from a set of low-level heuristics, which heuristic to apply at each stage of the optimization process. Although it was theoretically shown that, for a wide range of parameter settings, RLHH does not learn to select heuristics appropriately for the LeadingOnes benchmark~\cite{alanazi2016limits}, Oliveto et al.~\cite{oliveto2026runtime} recently proved that, with appropriate parameter values, RLHH equipped with two random local search operators optimizes LeadingOnes in the best possible expected running time achievable with the two operators, up to lower-order terms. Furthermore, Antipov and Carola~\cite{AntipovD26} theoretically analyzed online algorithm selection, which aims to switch among several optimization algorithms from a given portfolio to maximize performance. They presented the first theoretical example in which switching between two algorithms, the $(1+\lambda)$-EA and the $(1+(\lambda,\lambda))$-GA, solves the OneMax problem asymptotically faster than either algorithm used in isolation.

The theoretical analysis of learning-guided EAs remains in its infancy. In the few existing theoretical studies mentioned above, the learning mechanisms are often substantially simplified. Moreover, many important theoretical questions have received little attention. For example, how do learning errors influence optimization dynamics? What level or type of prediction accuracy is required for successful optimization? How can we analyze the generalization performance of a learning-guided EA—that is, its performance on unseen problem instances after being generated or trained from a set of training instances? How should distribution shifts across problem instances be handled? And how can learning complexity and optimization complexity be jointly characterized? Addressing these questions calls for further theoretical investigation into this rapidly growing topic.

\subsection{Theory of EAs Combined with Large Language Models}

Recently, there has been growing interest in integrating EAs with LLMs. On the one hand, many LLM-related tasks—such as prompt evolution, adversarial prompt generation, and agent-pipeline optimization—are black-box, expensive, and often multi-objective optimization problems. Although EAs have already been applied to these tasks, their theoretical properties remain largely unexplored. On the other hand, recent self-evolving systems~\cite{FunSearch,alphaevolve,EoH,liu2026eoh,lu2026advancing,lu2026self} employ LLMs as variation operators within evolutionary frameworks to evolve algorithms and heuristics, i.e., key algorithmic components, represented as computer programs. These systems have achieved striking empirical success, producing high-performing algorithms for classical combinatorial optimization problems, open mathematical problems, and chip placement. Recent work has further begun to move toward more agentic formulations~\cite{maus2026purely,brunzema2026agentic,chen2026closer,gao2026agentic}, in which the LLM controls an evolving optimization campaign rather than serving as a single fixed operator. Before proposing a candidate solution, the LLM may inspect the current search state—including task descriptions, variable semantics, domain knowledge, and search history—execute code, invoke domain-specific tools, observe their outputs, and decide which action to take next. However, there is still no theoretical understanding of how such LLM-based operators or control mechanisms affect convergence, running time, or approximation guarantees. Theoretical analysis of this emerging direction would therefore be both timely and highly valuable.

Theoretical analyses of EAs are typically conducted by experts and require substantial domain expertise and effort. However, frontier LLMs have recently demonstrated remarkable mathematical capabilities, including resolving long-standing conjectures with Lean-checked proof certificates. Looking ahead, it is therefore desirable to facilitate the theoretical analysis of EAs by leveraging LLMs together with Lean-verified proof certificates, as exemplified by recent attempts~\cite{lehre2026agentic}. This direction may lead to more significant theoretical advances.

\section{Conclusion}

EAs have found many successful real-world applications, yet they are often regarded as purely heuristic optimization methods. This paper introduces the theory of evolutionary computation with the aim of helping researchers outside the theory community, and even outside the evolutionary computation community, recognize that, after many years of substantial effort, EAs now also have rigorous theoretical foundations, despite the significant challenges involved in their theoretical analysis.

We first introduce the theory of evolutionary computation by describing how theoretical studies of EAs have evolved: from early classical results, such as the schema theorem and the no free lunch theorem, to convergence properties that hold for most practical EAs, and finally to running time analysis, which has become a central topic in current theoretical research and investigates the efficiency of EAs as well as the effects of their major components on performance.

We then discuss why the theory of evolutionary computation is needed from three perspectives: understanding the behavior of EAs, guiding their design, and developing EAs with theoretical guarantees. Through illustrative examples, we show how theory helps explain the roles of maintaining population diversity, treating constraint violation as an explicit objective in constraint handling, favoring individuals in sparse or underexplored regions during parent selection, using crossover to recombine diverse solutions, and maintaining an archive of non-dominated solutions in MOEAs. We further show how theory can challenge standard algorithmic choices and inspire improved alternatives, such as replacing standard bit-wise mutation with heavy-tailed mutation to better escape local optima, rethinking fitness reevaluation in noisy optimization and introducing threshold-based reevaluation strategies, and reconsidering deterministic population updates in MOEAs in favor of non-elitist mechanisms. These examples are carefully selected to cover the main components of EAs and are organized according to the general procedure of EAs for clarity. We also discuss how theory can support the development of EAs with provable guarantees, using EAs for the general subset selection problem as an example: these algorithms achieve the best-known polynomial-time approximation guarantees for subset selection and several of its variants, and can outperform state-of-the-art methods such as greedy algorithms and local search in noisy and dynamic environments. Finally, we explain why theoretical analysis is essential for obtaining these benefits and emphasize that theoretical and empirical studies are complementary.

We conclude by discussing promising future directions for the theory of EAs, with particular attention to the theoretical analysis of learning-guided EAs and EAs combined with LLMs, in addition to running time analyses of EAs in real-world optimization scenarios. Accelerating EAs with data-driven learning and integrating EAs with LLMs are promising directions that have attracted rapidly growing interest. However, their theoretical analysis remains in its infancy and deserves further investigation.

\section*{Acknowledgements} 

This work was supported by the National Science and Technology Major Project (2022ZD0116600), the National Science Foundation of China (62276124), and the Fundamental Research Funds for the Central Universities (14380020). I would like to thank Benjamin Doerr for his tutorial, ``A Gentle Introduction to Theory (for Non-Theoreticians),'' regularly presented at the ACM Conference on Genetic and Evolutionary Computation, which has provided valuable guidance for writing this review. I am also very grateful to Frank Neumann and Dirk Sudholt for their helpful suggestions on the original draft, and to the associate editor and anonymous reviewers for their constructive comments and suggestions, which greatly improved this review.

\bibliographystyle{fcs}
\bibliography{ref}

\begin{biography}{ChaoQian}
Chao Qian is a Professor in the School of Artificial Intelligence, Nanjing University. His research interests include evolutionary learning, black-box optimization, recursive self-improvement, AI4EDA, and AI4Science. He has published the book Evolutionary Learning: Advances in Theories and Algorithms, and over 80 first/corresponding-authored papers in top-tier journals (PNAS, Nature Communications, AIJ, ECJ, TEC, Algorithmica, TCS, TCAD) and conferences (AAAI, IJCAI, ICML, NeurIPS, ICLR, DAC, DATE). He has won the ACM GECCO’11 Best Theory Paper Award, DATE’25 Best Paper Award, ACM SIGEVO Humies Award twice, and Huawei Spark Award five times. He received the 2023 CCF-IEEE CS Young Computer Scientist Award. He serves as a Program Co-Chair of PRICAI’25, and on the editorial board of AIJ, ECJ, IEEE TEC, ACM TELO, etc.
\end{biography}

\end{document}